\documentclass{article}

\usepackage[margin=1in]{geometry}
\usepackage[round,authoryear]{natbib}

\usepackage[utf8]{inputenc}
\usepackage[T1]{fontenc}
\usepackage[hidelinks]{hyperref}
\usepackage{url}
\usepackage{booktabs}
\usepackage{amsmath}
\usepackage{amsfonts}
\usepackage{amssymb}
\usepackage{nicefrac}
\usepackage[expansion=false]{microtype}
\usepackage{xcolor}
\usepackage{graphicx}
\usepackage{float}

\title{Geometric Deformation Does Not Imply Task-Relevant Information Degradation in Neural Representations}

\author{
Kazuo Ishii\textsuperscript{1,*},
Bishnu Prasad Gautam\textsuperscript{1},
and Saher Javaid\textsuperscript{2}\\[0.5em]
\small \textsuperscript{1}Department of Applied Information Engineering,\\
\small Faculty of Engineering, Suwa University of Science,\\
\small Chino 391-0292, Nagano, Japan\\[0.4em]
\small \textsuperscript{2}Department of Information Engineering, Kanazawa Gakuin University,\\
\small Kanazawa 920-1392, Ishikawa, Japan\\[0.4em]
\small \textsuperscript{*}Correspondence:
\href{mailto:kishii@rs.sus.ac.jp}{\texttt{kishii@rs.sus.ac.jp}}
}

\date{}

\begin{document}

\maketitle

\begin{abstract}
Geometric change in a neural representation is often treated as evidence that information has been altered or lost, although these are distinct properties of representation dynamics. We formalize this distinction by separating geometric deformation, $\Delta_t$, from task-relevant information degradation, $\delta_t$, along a recursive trajectory of observable representations. We operationalize geometric deformation using adjacent-layer centered kernel alignment (CKA), task-relevant accessibility using layer-wise linear probes, and representational dimensionality using entropy-based effective rank. In a proof-of-concept study of BERT-base on SST-2 over five random training subsamples, mean linear-probe accuracy rises from $0.733\pm0.004$ at layer 1 to $0.831\pm0.016$ at layer 11 before decreasing to $0.816\pm0.006$ at layer 12, while effective rank continues to increase from 235.0 to 437.8. Adjacent-layer geometric deformation follows a different trajectory and does not systematically coincide with probe degradation. 
These results provide empirical evidence that geometric reorganization,
effective dimensionality, and task-relevant linear accessibility can follow distinct trajectories.
Representation change should therefore not be interpreted as information degradation without an explicit task-relevant preservation measure.
\end{abstract}

\section{Introduction}

Understanding how internal representations evolve across the layers of neural language models is a central problem in mechanistic and representation-based interpretability. Previous studies have revealed rich geometric structure in neural representations, including similarities across models, layers, and training stages~\citep{kornblith2019similarity,raghu2017svcca,morcos2018insights}. However, geometric change alone is difficult to interpret: a large change in representation geometry does not necessarily imply a loss of task-relevant information.

We study this problem by treating internal representations as trajectories across successive transformations. Let $h_t$ denote an observable representation at layer or computational step $t$. Building on the Platonic Projection Structures (PPS) framework~\citep{ishii2026pps}, we write
\begin{equation}
    h_{t+1} = \Pi_t(h_t),
    \label{eq:recursive}
\end{equation}
where $\Pi_t$ denotes the effective observable transformation from $h_t$ to $h_{t+1}$. The sequence $\{h_0,h_1,\ldots,h_T\}$ therefore defines a representation trajectory rather than a collection of isolated states. In the present empirical analysis, $\Pi_t$ is used as a transition operator; no idempotence assumption such as $\Pi_t^2=\Pi_t$ is required.

Within this trajectory, we distinguish two quantities: geometric deformation $\Delta_t$, which measures representational change between successive states, and information degradation $\delta_t$, which measures the loss of task-relevant accessibility. The two need not coincide. A representation may undergo substantial geometric reorganization while preserving task-relevant distinctions, whereas a comparatively small geometric change may remove distinctions important for downstream computation. This distinction is related to, but different from, information-theoretic accounts of representation learning and compression~\citep{tishby2015deep,shwartz2017opening,achille2018emergence}.

Our contributions are threefold. First, we formulate layer-wise neural representations as recursive trajectories and explicitly distinguish geometric deformation from task-relevant degradation. Second, we operationalize this distinction using CKA, entropy-based effective rank, and layer-wise linear probing. Third, experiments with BERT-base on SST-2 over five random training subsamples show that geometric deformation, representational dimensionality, and task-relevant linear accessibility follow distinct layer-wise trajectories. The central empirical question is therefore not whether representations change, but whether geometric change is a reliable surrogate for degradation in task-relevant accessibility.

\section{Geometric Deformation and Information Degradation}

\subsection{Representation Trajectories}

Let $h_t \in \mathcal{H}_t$ denote an observable representation at layer or computational step $t$. We describe the transition between successive representations as
\begin{equation}
    h_{t+1} = \Pi_t(h_t),
    \label{eq:transition}
\end{equation}
where $\Pi_t$ denotes the effective transformation from $\mathcal{H}_t$ to $\mathcal{H}_{t+1}$. Successive transformations generate a representation trajectory
\begin{equation}
    \mathcal{T}_h = \{h_0,h_1,\ldots,h_T\},
\end{equation}
with
\begin{equation}
    h_{t+n}
    =
    \Pi_{t+n-1}\circ\cdots\circ\Pi_t(h_t).
\end{equation}

This formulation allows internal representations to be analyzed as an evolving sequence rather than as isolated layer-wise states. Importantly, the magnitude of a transition in representation space does not by itself determine whether task-relevant information has been preserved.

\subsection{Separating $\Delta_t$ and $\delta_t$}

We define geometric deformation between successive representations as
\begin{equation}
    \Delta_t
    =
    D_{\mathrm{geo}}(h_{t+1},h_t),
    \label{eq:delta_geo}
\end{equation}
where $D_{\mathrm{geo}}$ is a representational distance measure chosen to respect the invariances relevant to the analysis. In the experiments below, we use a CKA-based distance.

Let $Q(h_t)$ denote a task-relevant preservation functional associated with representation $h_t$. We define information degradation as
\begin{equation}
    \delta_t
    =
    \left[Q(h_t)-Q(h_{t+1})\right]_+,
    \qquad
    [x]_+ = \max(x,0).
    \label{eq:delta_info}
\end{equation}
Thus, $\delta_t>0$ only when task-relevant accessibility decreases after the transformation.
Accordingly, $\delta_t$ represents degradation relative to the chosen task
and readout family, rather than a decrease in the total information contained
in the representation.

The key distinction is that geometric deformation and information degradation describe different properties of the same transition:
\begin{equation}
    \Delta_t > 0
    \;\not\Rightarrow\;
    \delta_t > 0.
    \label{eq:nonimplication}
\end{equation}
A representation may undergo substantial geometric reorganization while preserving task-relevant information. Conversely, a small geometric change may still alter distinctions important for a particular task. Geometric change alone should therefore not be interpreted as evidence of information degradation.

\subsection{Operational Measures}

For a set of $n$ examples, let $H_l\in\mathbb{R}^{n\times d}$ denote the matrix of centered layer-$l$ representations. We operationalize adjacent-layer geometric deformation using linear CKA~\citep{kornblith2019similarity}:
\begin{equation}
    \Delta_l^{\mathrm{CKA}}
    =
    1-\mathrm{CKA}(H_l,H_{l+1}).
    \label{eq:cka_delta}
\end{equation}
Larger values indicate lower representational similarity between adjacent layers.

To characterize effective dimensionality, let $\sigma_i$ denote the singular values of the centered matrix $H_l$ and define
\begin{equation}
    p_i = \frac{\sigma_i}{\sum_j \sigma_j}.
\end{equation}
Following \cite{roy2007effective}, the entropy-based effective rank is
\begin{equation}
    d_{\mathrm{eff}}(H_l)
    =
    \exp\!\left(-\sum_i p_i\log p_i\right).
    \label{eq:effective_rank}
\end{equation}
This quantity describes representational dimensionality and is not itself interpreted as a measure of information preservation or degradation.

\section{Experiments}

\subsection{Experimental Setup}

We conduct a proof-of-concept layer-wise analysis 
using the SST-2 binary sentiment classification dataset~\citep{socher2013recursive}
and the pretrained \texttt{bert-base-uncased} model~\citep{devlin2019bert}. 
For each random seed $s\in\{42,43,44,45,46\}$, we sample 5,000 examples from the SST-2 training set and evaluate the model on the 872-example development set. The same development examples are used at every layer. We extract the \texttt{[CLS]} representation from the embedding output and from each of the 12 Transformer layers. Because the uncontextualized layer-0 \texttt{[CLS]} vector has a special status and negligible sample-dependent variation before self-attention, our primary layer-wise interpretation focuses on Transformer layers 1--12.

To measure task-relevant accessibility, we train a standardized logistic-regression linear probe independently at each layer, 
following the layer-wise probing paradigm of \citet{alain2017understanding}.  
Let $A_l^{(s)}$ denote development accuracy at layer $l$ for seed $s$. Degradation is computed independently for each seed as
\begin{equation}
    \delta_l^{(s)}
    =
    \left[A_l^{(s)}-A_{l+1}^{(s)}\right]_+.
    \label{eq:seed_degradation}
\end{equation}
We report the mean and standard deviation across the five seeds. Because the positive-part operator is nonlinear,
\begin{equation}
    \mathbb{E}[\delta_l]
    \neq
    \left[\mathbb{E}[A_l]-\mathbb{E}[A_{l+1}]\right]_+
\end{equation}
in general. Probe performance is interpreted as task-relevant \emph{linear accessibility}, not as the total information content of a representation.

To measure geometry, we compute linear CKA between adjacent development-set representation matrices and report $\Delta_l^{\mathrm{CKA}}$ from Eq.~\eqref{eq:cka_delta}. We additionally compute $d_{\mathrm{eff}}(H_l)$ from Eq.~\eqref{eq:effective_rank}. Because the pretrained model and development examples are fixed, CKA and effective rank are deterministic under this protocol; seed-dependent variability arises from the 5,000-example training subsamples and the corresponding probe fits.

\subsection{Layer-wise Representation Dynamics}

\begin{figure}[H]
    \centering
    \IfFileExists{figure1_representation_dynamics_multiseed.pdf}{%
        \includegraphics[width=0.85\linewidth]{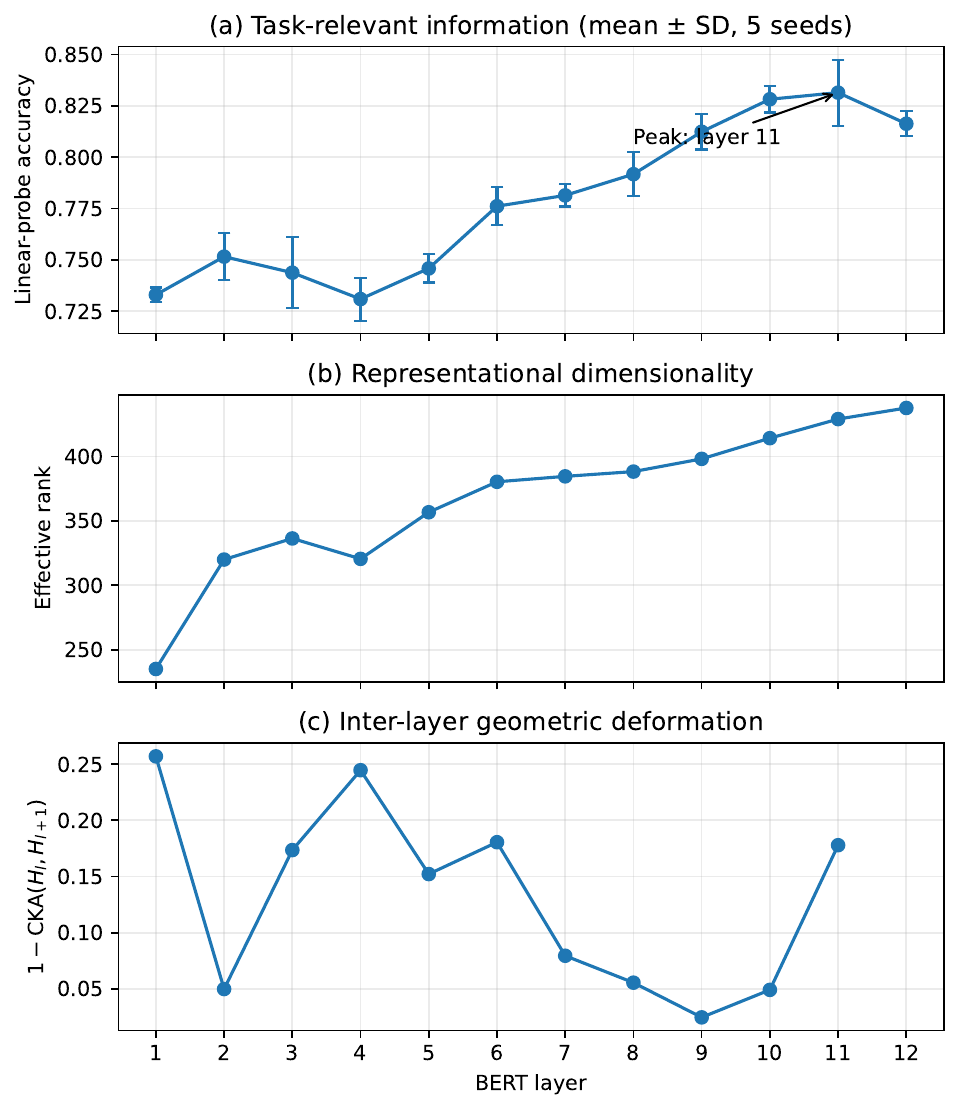}%
    }{%
        \fbox{\parbox{0.94\linewidth}{\centering
        Figure file \texttt{figure1\_representation\_dynamics\_multiseed.pdf} not found.\\
        Place the generated figure in the same directory as this TeX file.}}
    }
    \caption{Layer-wise representation dynamics in BERT-base on SST-2. Top: linear-probe accuracy averaged over five random training subsamples (mean $\pm$ standard deviation). Middle: entropy-based effective rank of the hidden representation. Bottom: adjacent-layer geometric deformation measured as $1-\mathrm{CKA}(H_l,H_{l+1})$. Task-relevant linear accessibility, effective dimensionality, and geometric deformation follow distinct trajectories.}
    \label{fig:representation-dynamics}
\end{figure}

Figure~\ref{fig:representation-dynamics} shows that the three quantities do not evolve identically. Mean linear-probe accuracy increases from $0.733\pm0.004$ at layer 1 to $0.828\pm0.006$ at layer 10 and reaches a maximum of $0.831\pm0.016$ at layer 11 before decreasing to $0.816\pm0.006$ at layer 12. Thus, task-relevant linear accessibility generally improves through the network but does not increase monotonically through the final layer.

Effective rank follows a different trajectory. It increases from 235.0 at layer 1 to 398.2 at layer 9, 414.3 at layer 10, 429.1 at layer 11, and 437.8 at layer 12. In particular, effective dimensionality continues to increase from layer 11 to layer 12 even as mean probe accuracy decreases. The final-layer decrease in task accessibility therefore does not correspond to a collapse in effective dimensionality.

Geometric deformation also follows a distinct profile. The adjacent-layer CKA deformation is $0.049$ for the layer-10-to-11 transition but rises to $0.178$ for the layer-11-to-12 transition. Earlier transitions can exhibit even greater deformation without corresponding probe degradation: for example, $\Delta_1^{\mathrm{CKA}}=0.257$ while the mean seed-wise degradation is zero, and $\Delta_4^{\mathrm{CKA}}=0.245$ while the mean degradation is only $0.0018$. Thus, the magnitude of geometric deformation is not a direct indicator of task-relevant degradation.

\subsection{Deformation and Degradation Dissociate}

The results across the five seeds reveal several forms of dissociation among the layer-wise trajectories. First, substantial geometric change can occur with negligible degradation. Second, task-relevant accessibility can improve while representation geometry continues to reorganize. Third, effective rank can increase even when task-relevant accessibility subsequently decreases.
These observations indicate that geometric deformation, effective-dimensionality
change, and task-relevant degradation characterize distinct aspects of
representation dynamics and need not vary in tandem.
The distinction is particularly visible in the late layers. From layer 10 to layer 11, mean accuracy increases slightly, from 0.828 to 0.831, despite nonzero seed-wise degradation in a subset of runs. From layer 11 to layer 12, mean accuracy decreases to 0.816, while effective rank increases from 429.1 to 437.8 and geometric deformation reaches 0.178. This combination is inconsistent with a simple account in which representational deterioration is equivalent to geometric collapse or dimensional contraction.

\section{Discussion}

The results support the central claim that geometric deformation should not be used as a surrogate for task-relevant information degradation. CKA quantifies structural change in representation geometry, whereas the linear probe quantifies the accessibility of task-relevant distinctions under a restricted readout family. 
These quantities answer different questions and therefore need not vary in tandem.

The effective-rank trajectory provides an additional constraint on interpretation. In the final layers, effective dimensionality continues to increase even after mean probe performance peaks. This suggests that a representation may become geometrically richer or differently organized without improving accessibility for a particular task. Conversely, degradation of linear accessibility need not imply representational collapse. The observed late-layer pattern is therefore better described as reorganization with task-dependent changes in accessibility than as a single scalar notion of representational quality.

These conclusions are intentionally limited. The present study uses one pretrained model family, one dataset, one task, one representation token, and one probe family. Linear-probe accuracy does not measure total mutual information, and CKA captures only one notion of geometric similarity. The five seeds vary the training subsample and probe fitting but not the pretrained representation geometry itself. Accordingly, the results should be interpreted as proof-of-concept evidence of dissociation, not as a universal law of Transformer representations.

Future work should test whether the same separation holds across model families and scales, alternative linguistic tasks, token- and sequence-level representations, nonlinear probes, and other geometry-sensitive metrics. The recursive PPS perspective also suggests extensions to fine-tuning trajectories, teacher--student dynamics, and other settings in which the observable representation is repeatedly transformed.

\section{Conclusion}

We introduced a recursive representation-dynamics framework that separates geometric deformation $\Delta_t$ from task-relevant degradation $\delta_t$. In BERT-base on SST-2, geometric deformation, effective dimensionality, and task-relevant linear accessibility follow distinct layer-wise trajectories across five random training subsamples. Large geometric changes do not systematically imply degradation, and effective rank can continue to increase after task accessibility peaks. Representation change should therefore not be interpreted as information degradation without an explicit task-relevant preservation measure.

\IfFileExists{references.bib}{%
\bibliographystyle{plainnat}
\bibliography{references}

\begin{thebibliography}{1}
\bibitem{fallback} References are omitted in this standalone fallback build. Place \texttt{references.bib} in the same directory for the submission build.
\end{thebibliography}
}{%

}

\end{document}